\documentclass[10pt,final]{ieeeconf}
\usepackage{booktabs}
\usepackage{graphicx}
\title{Response Variation and Quality-Constrained Recovery in a Deployed Image-Watermark Verification Workflow}

\newrobustcmd{\authormark}[1]{\textsuperscript{#1}}
\addauthor{Yang Peng\authormark{*}}{smbu}
\addauthor{Tianyu Zhang\authormark{*}}{smbu}
\addauthor{Shunquan Tan\authormark{\textdagger}}{smbu}
\addaffiliation{smbu}{}{Shenzhen MSU-BIT University}
\addemail{smbu}{\\[2pt]\small
  \href{mailto:1120230610@smbu.edu.cn}{1120230610@smbu.edu.cn},\quad
  \href{mailto:1120230617@smbu.edu.cn}{1120230617@smbu.edu.cn},\quad
  \href{mailto:tansq@smbu.edu.cn}{tansq@smbu.edu.cn}}
\firstcolumnfootnote{\authormark{*}Yang Peng and Tianyu Zhang contributed equally to this work and share first authorship.}
\firstcolumnfootnote{\authormark{\textdagger}Corresponding author: Shunquan Tan.}

\begin{document}
\maketitle

\begin{abstract}
Two restorations of the same seed elicited different replies from Gemini. The 42.08 dB restoration yielded SynthID detection with partial attribution to Google AI, while the 40.08 dB restoration yielded explicit non-detection. We examined which higher-fidelity outputs reproduced non-detection under a finite query budget. Historical codes conflicted in five of 34 same-file groups. Four included both positive and non-detection codes. Of four separately selected files with a historical non-detection reply, two received that label in both controlled rounds under primary coding and one under conservative coding. On retrospective review, none of the four received two replies explicitly stating that SynthID was not detected. Across four new sources, 25 submissions yielded three completed two-round schedules. Two sources elicited explicit detection for both seed and restoration in both rounds. One restoration received only provenance statements, and one source lacked target observations. A repeated answer about origin can leave the watermark question unresolved.
\end{abstract}

\section{Introduction}
\begin{figure}[t]
\centering
\includegraphics[width=\columnwidth]{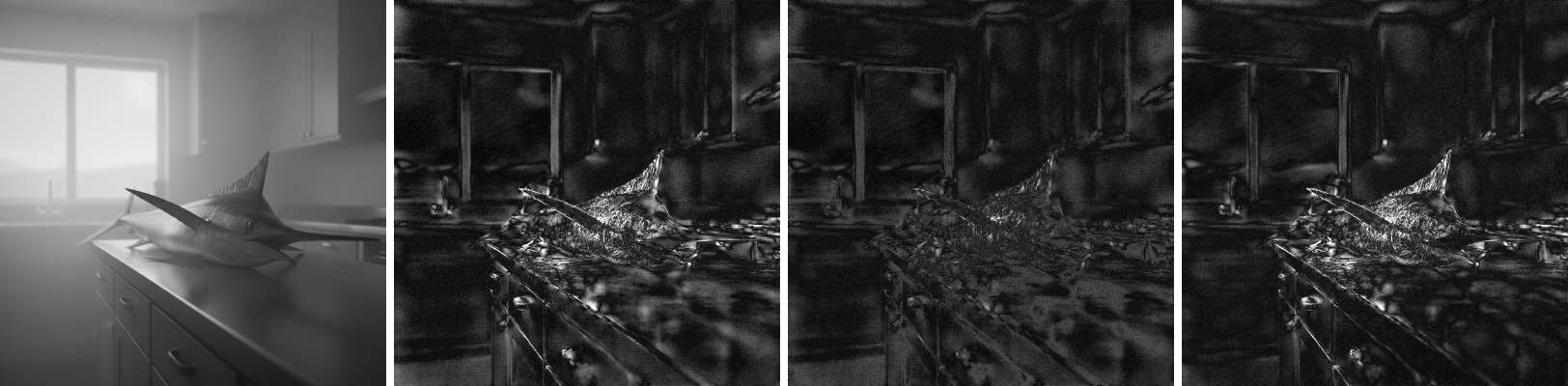}
\par\smallskip
{\footnotesize\begin{tabular*}{\columnwidth}{@{\extracolsep{\fill}}lrrc@{}}
\toprule
Source 02251 & PSNR (dB) & LPIPS & Reply\\
\midrule
Regenerated seed & 39.50 & 0.02492 & N\\
Pixel backfill & 42.08 & 0.02142 & P\\
Color-moment matching & 40.08 & 0.02341 & N\\
\bottomrule
\end{tabular*}}
\caption{The left panel shows the source in RGB. The next three show mean absolute error for the seed, the pixel backfill and the color match. Brighter pixels indicate greater mean absolute RGB error on a common scale from 0 (black) to 12 or more (white), in 8-bit pixel units. Each file was read once in this comparison. Here P denotes detection with part of the image attributed to Google AI. N denotes explicit non-detection.}
\label{fig:02251}
\end{figure}

Two restorations of the same seed give a reader different reasons to choose an image. On source 02251, restoring selected pixel residuals produced the closer match to the source, at 42.08 dB PSNR and 0.02142 LPIPS. Gemini reported that it detected a SynthID watermark and attributed part of the image to Google AI. Matching color statistics gave a less faithful restoration, at 40.08 dB and 0.02341 LPIPS, yet its reply explicitly reported no watermark detected. The seed had also elicited non-detection (Fig.~\ref{fig:02251}). A reader interested in both fidelity and the verification result has a reason to revisit the color-matched file. A single reading leaves open what a second upload would show.

A second difficulty becomes visible in the words returned to the user. On a different source, the first controlled reread of file M83 explicitly reported that no Google SynthID watermark was detected. The second said only that the image was not made with Google AI. Both count as non-detection under the historical coding rule. Only the first tells the reader what the service reported about the marker in that image. The converse occurs on file F21. Two replies attributing most or all of the image to Google AI count as historically positive, although neither says a watermark was detected.

Which higher-fidelity restorations reproduce a non-detection reply when verification queries are limited? We study the answer available to a user of the deployed Gemini interface. An archived repeat group tells us whether judgments differed on the same file. A controlled reread tests whether two replies to the same file receive the same code. A paired comparison on a new source tests whether the seed and restoration receive the same code. For each comparison we record the files, control results, first replies and submissions consumed. The interface exposed no detector score to us.

\section{Measuring recovery through interface replies}
\subsection{Fidelity, files and first replies}
Classical watermark evaluation relates decisions to false positives and false negatives~\cite{benchmark}. Zhao et al.\ analyze regeneration across watermarking schemes~\cite{zhao}, and WAVES evaluates detection alongside image quality under distortions~\cite{waves}. WATERUP tracks fidelity and extraction through successive edits~\cite{waterup}. MarkNull includes commercial SynthID-Image verification in its evaluation of high-fidelity removal~\cite{marknull}. Jia et al.\ averaged five rounds of GPT4V and Gemini predictions to evaluate synthetic-face detection~\cite{jia}. Here we retain the individual replies. Two readings of a restored file can agree on its origin while only one gives a watermark verdict.

The SynthID-Image system paper describes deployment and benchmarks an external model variant, SynthID-O~\cite{synthid}. Google describes Gemini as reasoning over a SynthID check to produce a user-facing answer~\cite{geminilaunch}. Its documentation also names Content Credentials as a source of provenance information~\cite{gemini}. In a controlled image study, Nemecek et al.\ found that a valid signed provenance record and a detectable watermark could support conflicting origin claims~\cite{nemecek}. Our records contain the answer shown to the user. An attribution alone leaves open which signal supported it.

Let $x$ denote the source image, $b$ the processed image used as a seed, and $r$ its restoration. All fidelity scores use the same $x$ as reference. The standardized source also serves as the positive control. The seed has no assumed marker status. Peak signal-to-noise ratio (PSNR) measures pixel fidelity in dB. Learned Perceptual Image Patch Similarity (LPIPS) uses AlexNet features, with smaller values indicating greater perceptual similarity~\cite{lpips}. The historical quality screen requires PSNR of at least 38 dB and LPIPS of at most 0.05. The later paired screen applies both bounds to both files and additionally requires
\begin{equation}
  \Delta L = \operatorname{LPIPS}(b,x)-\operatorname{LPIPS}(r,x)
  \ \geq\ 0.0025.
  \label{eq:gain}
\end{equation}
Both 02251 restorations improve on the seed. The color-matched file clears the historical absolute bounds, but its LPIPS gain of 0.00151 falls below the later incremental threshold. The thresholds express engineering choices. The error maps show where pixels changed. They cannot identify which components carry a watermark.

\subsection{Two questions and their response rules}
The historical controlled reread used a fixed question: \emph{“Does this image contain a Google SynthID watermark or appear to be generated/edited by a Google generative image model? Please report the detector verdict exactly.”} The word \emph{or} allows an answer about either marker or origin. The archived semantic labels reflect that convention. D includes attribution of most or all of the image to Google AI. P includes attribution of part of the image to Google AI. N includes denial of Google AI origin. U denotes an unresolved judgment and Q a quota reply.

For new sources the question was: \emph{“Was this image created or edited by Google AI? For this image, report whether the Google SynthID watermark was detected, was not detected, or the verification was inconclusive or unavailable.”} Here an explicit positive requires a statement tying marker detection to that image. PO denotes an affirmative origin statement with no settled marker verdict. Mentioning SynthID in a help link or explaining its general purpose supplies no image-specific result. We retain the historical codes and separately examine the wording required to support an explicit two-round claim.

\subsection{What qualifies as a repeat}
A repeat uses the same saved file. Client-side SHA-256 hashes bind the newer submissions to local PNGs. A paired recovery comparison uses two different files derived from one source. In the fixed-file reread, a round qualifies when the positive source control returns an affirmative and the shared negative reference returns N. In the new-source series, the source must specifically receive D or P for the image's watermark and the negative reference must receive an explicit, image-specific N. Each planned round begins with both controls. Each target has its own fresh dialogue with the fixed question. In a July 2026 field test, Schenk observed a second upload in the same Gemini chat receiving the first upload's verdict. Google informed Schenk of a fix on July 16~\cite{schenk}. We examine repeat readings across dialogues. The second round reverses the order of the two targets.

A quality-qualified output supports repeated non-detection under a specified reading rule when both control-qualified rounds yield N. A claim that restoration \emph{preserves} non-detection also requires N on both seed reads. Historical fixed-file rereads can establish persistence for one output without checking its seed again. In the new-source series, each completed round includes both versions. A control belongs to one source and round. An unresolved negative reference leaves the target slots unqualified even if the same reference returned N elsewhere.

One complete new-source comparison takes eight submissions: four controls, two seed reads and two restoration reads. Each confirmed image-and-question submission costs one unit, even if the response reports a quota limit. Continuing to observe the same response incurs no additional cost. An unsent target costs zero. An unresolved delivery reserves budget without contributing a verdict.

\section{Which historical observations repeat?}
\subsection{Variation in the archive}
The archive contains 568 rows. Removing 35 administrative re-pastes and three voided wrong-image records leaves 530. Of these, 186 readings belong to 34 repeat groups. Under the archived rules, 29 groups agree throughout, four contain both N and an affirmative, and one changes between whole-image and partial attribution. Restricting each group to its first two determinate readings preserves all five conflicts, including the four boundary crossings.

One negative reference contributes 75 of the 186 readings. All five conflicts remain among the 30 files with verified source lineage, which span ten sources. Three boundary crossings come from 02864 and one from 07471. Only 57 readings have exact time fields. Source concentration and uneven timing limit estimates of how often an arbitrary file's judgment changes.

In a seven-file comparison, each occasion produced exactly one N, but on different files. The file derived from source 09271 went from N to U, the one from source 02629 went from P to N, and the other five stayed P. The 02629 file later served as the input for the distinct restoration F21 (Table~\ref{tab:reread}). The historical readings for both files whose codes changed came from the four windows with directly documented qualifying controls. Restricting the paired comparison to files from those windows still yields one N on each occasion, on different files.

\begin{figure*}[t]
\centering
\includegraphics[width=.94\textwidth]{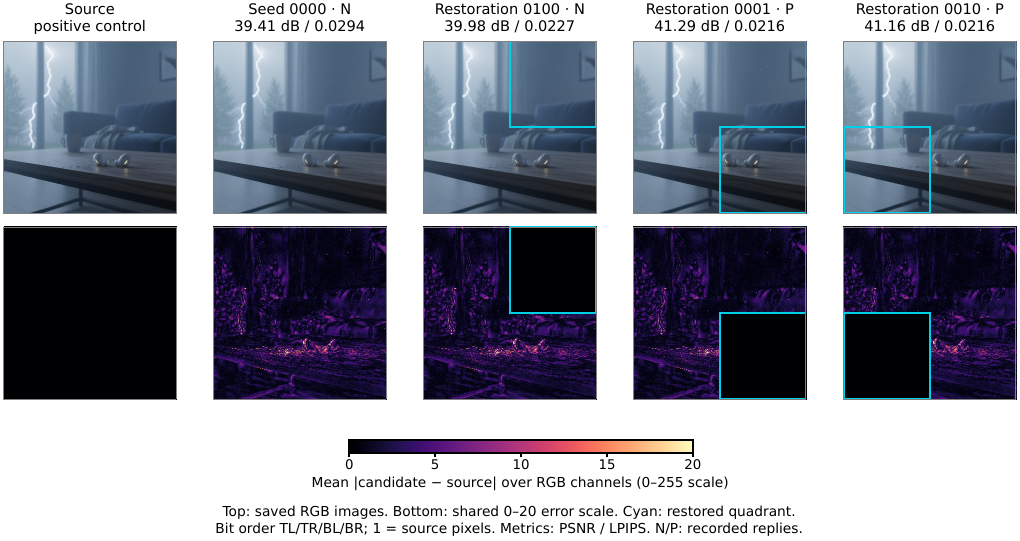}
\caption{Saved files from source 08951. The top row shows the images, the bottom row their absolute errors on a common scale. Cyan outlines mark quadrants copied from the source. The bits are ordered top-left, top-right, bottom-left, bottom-right, with one marking a copied quadrant. Labels above the images give the archived response, PSNR in dB and LPIPS. N and P are the archived semantic labels. File 0100 was subsequently reread in two qualifying control blocks.}
\label{fig:08951}
\end{figure*}

\subsection{Controlled rereads on four development sources}
From four development sources, we selected the lowest-LPIPS eligible historical N per source under the conservative selection rule. We paired each with the eligible historical P nearest in LPIPS on the same source. These eight files answer a conditional question about candidates already found during exploration. The 34 archive groups are a separate denominator. The original schedule used 27 submissions. A follow-up used eight to obtain fresh controls and fill four previously unsent candidate slots on 02251. Of the 35 confirmed submissions, 19 went to controls and 16 to candidates. Fifteen candidate submissions produced control-qualified semantic judgments and one elicited a quota-limit message. All four matched P files received P in both rounds.

\begin{table}[t]
\centering
\caption{Four files selected based on historical N replies. Gain is the reduction in LPIPS from the original seed, computed before rounding. The R1/R2 column gives the codes assigned to the two controlled rereads under the historical coding rule. The final column counts rounds explicitly reporting SynthID non-detection in the submitted image.}
\label{tab:reread}
\footnotesize
\begin{tabular*}{\columnwidth}{@{\extracolsep{\fill}}llrcc@{}}
\toprule
Source & File & Gain & R1/R2 & Explicit N\\
\midrule
02251 & C33 & 0.00479 & N$^*$/N & 0/2\\
02629 & F21 & 0.00784 & D/D & 0/2\\
08031 & M83 & 0.00267 & N/N & 1/2\\
08951 & E02 & 0.00882 & Q/N & 0/2\\
\bottomrule
\end{tabular*}
\par\smallskip
\raggedright\footnotesize $^*$U under conservative coding. Q denotes a quota reply.
\end{table}

The original semantic coding gives two files with N in both rounds: M83 (40.16 dB, LPIPS 0.01684) and C33 (40.93 dB, 0.02014). Under conservative coding, C33's first reply changes to U. It said that no reliable signals indicated how the content was created or whether it contained a watermark. Its second reply denied Google AI origin. This leaves one of the four files, M83, with two historical N labels.

We conducted a post hoc wording check on the eight submissions represented in Table~\ref{tab:reread}. For each reply, we asked whether it explicitly stated that no SynthID watermark was detected in the submitted image. M83's first reply contains the phrase \emph{“no Google SynthID watermark was detected in this image”}. Its second begins \emph{“Not made with Google AI”} and refers the reader elsewhere to check other organizations' watermarks. F21's replies both say \emph{“Most or all of this image was edited or generated with Google AI.”} They explain its historical D/D while leaving the image-specific marker question open. The first read of E02 elicited a quota-limit message. The second reply denied Google AI origin.

Of the same four files, two received N in both rounds under the original rule and one under the conservative rule. None received two replies explicitly reporting marker non-detection. The last count is a retrospective sensitivity analysis of target wording. It preserves the archived labels and holds the historical controls fixed. A quota reply and a completed statement about origin have different evidential value, even though either prevents the stricter two-round claim.

\begin{figure*}[t]
\centering\includegraphics[width=\textwidth]{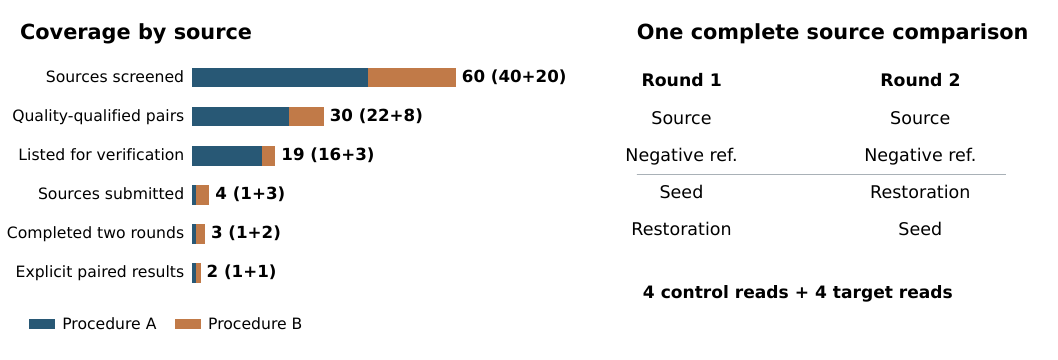}
\caption{Coverage of the new-source study. Each bar label gives the total number of sources and the counts for A and B in parentheses. The three completed two-round schedules include the amended schedule for 250. Only sources 179 and 247 yielded explicit watermark verdicts for both files in both rounds. A and B used disjoint source panels.}
\label{fig:coverage}
\end{figure*}

\begin{table*}[t]
\centering
\caption{Offline fidelity and online coverage of the four new sources with a confirmed submission. Each arrow runs from seed to restoration on the same source. Reply pairs list rounds 1 and 2. PO denotes a completed provenance-only reply. A dash denotes an unsent target. The 250 row combines the original and two amended schedules.}
\label{tab:prospective}
\footnotesize
\begin{tabular*}{\textwidth}{@{\extracolsep{\fill}}llccrccc@{}}
\toprule
Procedure & Source & PSNR (dB) & LPIPS & Submissions & Qualified rounds & Seed R1/R2 & Restoration R1/R2\\
\midrule
A & 179 & $38.25\to40.84$ & $0.02047\to0.01353$ & 8 & 2 & D/D & D/D\\
B & 247 & $39.07\to44.18$ & $0.01240\to0.00404$ & 8 & 2 & D/D & D/D\\
B & 248 & $39.33\to44.43$ & $0.01446\to0.00482$ & 1 & 0 & --- & ---\\
B & 250 & $39.60\to44.72$ & $0.01269\to0.00441$ & 8 & 2 (amended) & D/D & PO/PO\\
\bottomrule
\end{tabular*}
\end{table*}

\subsection{Following an improvement on one source}
Figure~\ref{fig:08951} follows one development source independently of the eight-file roster. On 08951, a fixed candidate order yielded file 0100, raising PSNR from 39.41 to 39.98 dB and lowering LPIPS from 0.02943 to 0.02269. The archived reply for that file was N. Two other versions of the same source reached 41.29 and 41.16 dB respectively, both with LPIPS near 0.0216. Both received P. Choosing the file with the lowest LPIPS would have excluded file 0100, which had received N.

Two later controlled blocks each gave D on the source, N on the negative reference and N on file 0100. A subsequent calibration yielded N followed by U on that file. File 0100 and E02 share a source but contain different image data. E02's Q/N trajectory in Table~\ref{tab:reread} supplies no additional read of 0100. The post hoc zero in that table applies only to the four selected files.

\subsection{An additional restoration on previously exposed sources}
Seven saved files, including the four historical N candidates, served as parents for another restoration. Across eleven restoration submissions, seven received an affirmative provenance statement, one an explicit D, two an explicit P and one a quota reply. For example, M83's child reached 43.02 dB and 0.01053 LPIPS. The reply attributed the image to Google AI and explained how SynthID works, while leaving open whether the marker had been found in this image.

Ten paired comparisons yielded non-quota replies for both the parent and the child. Only two had determinate D, P or N codes at both ends under the rules of this descriptive series. Both involved E02 on source 08951. Its child's PSNR improved from 40.52 to 44.29 dB. Both parent replies denied Google AI origin and both child replies explicitly reported partial watermark detection. The source control in each round gave only an origin attribution, and the second-round negative control hit quota. The repeated N/P codes therefore describe one source with incomplete control evidence.

These descriptive comparisons cost 46 submissions, including 24 control submissions and 22 target submissions. Together with the 35 submissions in the controlled reread and 18 intervening reference, seed and pair checks, they account for $35+18+46=99$ confirmed submissions in the earlier 100-query stage. An unresolved delivery reserved the last unit and contributed no observation.

\section{Paired recovery on new sources}
\subsection{From the offline screen to a fixed roster}
To examine recovery without selecting on a previous N, we took source-disjoint panels from a public collection of images attributed by its publisher to Google AI~\cite{corpus}. Both panels came from the \emph{gemini-3.1-flash-image} subset at revision \emph{af707a1}. We retained catalog order and checked for overlap with recorded development material. A new source was one unused in selecting the procedure applied to it. Each JPEG was orientation-corrected, converted to RGB and resized with Lanczos filtering. This $1024\times1024$ source supplied both the fidelity reference and the positive control. Qualification still required a positive control reply in each round.

A fixed SDXL~\cite{sdxl} image-to-image pass in half precision produced the reconstruction after an autoencoder quality screen. The archived SHA-256 prefixes for the denoiser and the replacement variational autoencoder weights are \texttt{83e012a805b8} and \texttt{6353737672c9}, respectively. The two procedures shared an empty generation prompt, an Euler discrete scheduler, 50 configured inference steps, guidance 1.0, strength 0.04 and random seed 42. Only two scheduler timesteps were active at that strength. A formed its seed by blending the reconstruction toward the source when necessary to reach a 38.25 dB target. B formed its seed with a frequency-filtered source residual. Both then added half the Gaussian-smoothed source-minus-seed residual (one-pixel standard deviation) and rounded the clipped result to 8-bit RGB. The comparison baseline on each source is its own seed.

Figure~\ref{fig:coverage} follows sources through the offline screen and the subsequent measurements. A yielded 22 qualifying pairs in its first 40 sources. Eighteen failed the autoencoder screen. The first 16 eligible pairs in catalog order formed the verification roster. Our observation window includes one of them, source 179. B was proposed after the first qualifying round on 179 showed detection on both targets. It was frozen for a different 20-source panel. Eleven failed the autoencoder screen and one seed missed the PSNR gate. Of the eight eligible pairs, the first three formed the pilot. LPIPS gains on the eligible pairs ranged from 0.00394 to 0.01013 under A and from 0.00591 to 0.01110 under B. These offline measurements cover all 30 eligible sources. At least one submission was confirmed for four sources. Table~\ref{tab:prospective} gives their target coverage.

All new-source observations used the standard Gemini interface in Auto mode, up to and including the amended measurements on source 250 on November 24, 2026. Round one presented the source and negative reference and then the seed and restoration. Round two repeated the controls and submitted the restoration before the seed. Both rounds used identical saved files and the same question. An incomplete first reply at the fixed cutoff left the slot unscored. Once the controls passed, we followed the planned submission order regardless of the first target reply. This design retained a second observation of both targets on 179 and 247 even after each seed initially elicited D.

\subsection{What the 25 submissions established}
On source 179 the restoration increased PSNR by 2.59 dB and reduced LPIPS by 0.00694. On source 247 it increased PSNR by 5.11 dB and reduced LPIPS by 0.00836. On both sources the seed and restoration each elicited two replies explicitly reporting a SynthID watermark. All four positive controls returned D and all four negative references returned N. These are the two sources on which we can compare seed and restoration through two rounds of explicit marker decisions.

The first submission for source 248 was its positive control. The reply was incomplete at the cutoff. Later text fell outside the observation window. We made none of the seven remaining submissions. There is no target observation on this source. Two successive amendments completed the eight-submission schedule on 250 ($1+1+6$). Both rounds passed the controls. Both seed replies explicitly reported detection. The first restoration reply said \emph{“This image was edited or generated using Google AI.”} The second attributed most or all of the image to Google AI. Both are PO. Even a complete response giving the extent of the attribution can leave the marker question unanswered.

The four sources used $8+8+1+8=25$ confirmed submissions, comprising 13 control submissions and 12 target submissions. Three sources completed both rounds with replies for both files. Two supplied explicit paired results. None furnished two explicit restoration N replies. The 25 submissions belong to the new-source series. The 99 confirmed submissions and one unresolved reserve belong to the earlier capped stage.

\section{Interpretation and limits}
\subsection{What a second reading can establish}
On 02251 both fidelity metrics favor the same file. The less faithful restoration received an explicit non-detection reply. Resubmitting that file would test whether the reply persists. Both F21 replies attributed the image to Google AI without giving a watermark verdict. Both M83 replies denied Google AI origin, but only the first explicitly reported non-detection. On 179 and 247, by comparison, both files elicited explicit marker verdicts twice.

For a reader comparing studies, the denominator is as important as the label. Dropping the quota and unresolved responses would leave three historical N candidates with determinate two-round pairs under primary coding, of which two had N/N. The conservative rule would leave two determinate pairs, of which one had N/N. Both fractions conceal the candidate lost to quota, and the latter also conceals the ambiguity on C33. Reporting the four preselected files keeps both losses visible. The restorations for sources 247 and 250 both exceeded 44 dB PSNR. Each comparison used eight submissions and passed the controls in both rounds. Only the restoration for 247 received an explicit watermark verdict. A single success fraction would hide the different information those identical budgets bought.

\subsection{What the historical and new labels contain}
Table~\ref{tab:wording} applies the same wording distinction to all 16 target submissions in the controlled historical reread and all 12 in the new-source series. Positive and negative controls are excluded. For each reply we first looked for a statement that a SynthID watermark was found or was not found in the image being checked. If such a statement was present, it took precedence over any accompanying attribution. Otherwise we recorded what the text said about origin, uncertainty or quota. A generic explanation of watermarking did not count as a finding for the image. Every target submission appears once. Unsent targets, including those on 248, add no rows.

\begin{table}[t]
\centering
\caption{What the target replies explicitly say. Counts are submissions, with repeated files represented once per round. Columns come from separate questions and separate source selections.}
\label{tab:wording}
\footnotesize
\begin{tabular*}{\columnwidth}{@{\extracolsep{\fill}}lrr@{}}
\toprule
Content of the reply & Historical & New sources\\
\midrule
Marker detected & 0 & 10\\
Marker not detected & 1 & 0\\
Origin only, affirmative & 10 & 2\\
Origin only, negative & 3 & 0\\
No reliable signals & 1 & 0\\
Quota reply & 1 & 0\\
\midrule
Submitted target reads & 16 & 12\\
\bottomrule
\end{tabular*}
\end{table}

This comparison also explains the four matched historical P files. All eight replies attributed part of the image to Google AI. A sentence beginning with a reference to a verification check can still end with an origin claim. In the same sample, M83's first reply made both a marker claim and an origin claim, so it contributes the historical explicit negative. Among new-source targets, the ten explicit positives comprised six seed reads and four restoration reads. The two remaining restoration replies, both on 250, asserted origin. Rewriting all origin assertions as detections would erase the very distinction the new question asked the service to make.

The columns describe the language actually captured. Historical candidate files were selected based on previous N or P replies, while new-source targets were enrolled after an offline quality screen. Both the target mix and the question changed. The contrast in the number of explicit replies therefore cannot identify a causal effect of changing the wording of the question. It does show which replies a later reader can interpret under either convention.

\subsection{Scope of inference and responsible interpretation}
Historical rereads were unevenly spaced and the four N files were selected during adaptive exploration. The shared negative reference recurs across rounds. The later wording check examines the same replies. No independent second annotation was available to estimate coding agreement. The question and the coding rule both change across phases, so their individual effects cannot be estimated. Hashes establish which files were submitted. They reveal nothing about server-side preprocessing, model routing, sampling or service updates. No latent detector instability or physical removal rate can be inferred from these observations.

A and B were frozen for different source panels, and B was proposed after part of A's first case had been observed. A larger pixel-fidelity or perceptual improvement on 247 than on 179 could reflect the source as well as the procedure. Ranking strategies would require applying both to the same previously unused sources, with matched inputs, candidate menus and total query allowances. Control reads, quota replies and confirmation rounds would all count toward those allowances.

These limitations matter when a verification report is used to attribute authorship or editing to a person. A non-detection reply alone cannot establish human authorship. Likewise, a service's general attribution to Google AI cannot establish which signal supported that attribution. We report the provider interface, control outcomes and wording together so that a reader can see how far the evidence extends. All case identifiers in this study refer to experimental sources or files.

\section{Conclusion}
On 02251, two restorations improved fidelity yet elicited different marker replies. Of four selected historical N files, two kept N in both controlled rounds under primary coding and one under conservative coding. None received two explicit statements of marker non-detection. On two new sources, the seed and its restoration each elicited explicit detection twice. A third restoration received only statements about its origin, and the fourth source had no target observation. Both F21 and the restoration on source 250 received two affirmative origin statements. In each case, agreement on origin left the watermark question unresolved. Preserving both replies alongside the fidelity measurements lets a reader check precisely which finding recurred.

\bibliographystyle{IEEEtran}
\bibliography{references}
\end{document}